\documentclass[10pt,twocolumn,letterpaper]{article}

\usepackage[pagenumbers]{cvpr}

\usepackage[utf8]{inputenc}
\usepackage[T1]{fontenc}
\usepackage{microtype}

\usepackage{mathtools}
\usepackage{amsthm}
\usepackage{nicefrac}
\usepackage{siunitx}

\usepackage{array,tabularx,colortbl,multirow,makecell}
\usepackage{pifont}

\definecolor{resultbestgreen}{HTML}{D5EED3}
\definecolor{resultsecondgreen}{HTML}{EDF7E9}
\newcommand{\resultbest}[1]{\cellcolor{resultbestgreen}#1}
\newcommand{\resultsecond}[1]{\cellcolor{resultsecondgreen}#1}
\newcommand{\resultranklegend}{Best and second-best are marked in darker and lighter green, respectively.}

\usepackage{wrapfig}
\makeatletter
\if@twocolumn\else
  \usepackage{etoc}
  \usepackage{multicol}
\fi
\makeatother
\usepackage{balance}
\usepackage{setspace}
\usepackage{mdframed}
\usepackage{tcolorbox}
\tcbuselibrary{breakable}

\usepackage{xr-hyper} %
\AtBeginDocument{%
  
  \crefname{algorithm}{Alg.}{Algs.}
  \Crefname{algorithm}{Algorithm}{Algorithms}
  \crefname{algocf}{Alg.}{Algs.}
  \Crefname{algocf}{Algorithm}{Algorithms}
  \crefname{figure}{Fig.}{Figs.}
  \Crefname{figure}{Figure}{Figures}
}

\definecolor{uclablue}{rgb}{0.15,0.45,0.68}
\definecolor{mygray}{gray}{.92}
\definecolor{codegreen}{rgb}{0,0.6,0}
\definecolor{codegray}{rgb}{0.5,0.5,0.5}
\definecolor{codepurple}{rgb}{0.58,0,0.82}
\definecolor{backcolour}{rgb}{0.95,0.95,0.92}
\usepackage{listings}

\lstdefinestyle{mystyle}{
    backgroundcolor=\color{backcolour},
    commentstyle=\color{codegreen},
    keywordstyle=\color{magenta},
    numberstyle=\tiny\color{codegray},
    stringstyle=\color{codepurple},
    basicstyle=\ttfamily\footnotesize,
    breakatwhitespace=false,
    breaklines=true,
    captionpos=b,
    keepspaces=true,
    numbers=left,
    numbersep=5pt,
    showspaces=false,
    showstringspaces=false,
    showtabs=false,
    tabsize=2
}

\usepackage{soul}

\newcommand{\supp}{\textit{Supplementary}\xspace}

\definecolor{gblue}{HTML}{4285F4}
\definecolor{gred}{HTML}{DB4437}
\definecolor{ggreen}{HTML}{0F9D58}

\newcommand{\model}{VLD-WAM\xspace}

\usepackage{acronym}
\makeatletter
\let\VLD@acronymUndoLabel\AC@undonewlabel
\renewcommand*{\AC@undonewlabel}[1]{%
  \VLD@acronymUndoLabel{#1}%
  \VLD@acronymUndoLabel{#1@cref}%
}
\let\VLD@acronymOverriddenMessage\AC@overriddenmessage
\renewcommand*{\AC@overriddenmessage}[3]{%
  \VLD@acronymOverriddenMessage{#1}{#2}{#3}%
  \@ifpackageloaded{cleveref}{%
    \VLD@acronymOverriddenMessage{#1}{#2}{#3@cref}%
  }{}%
}
\makeatother
\acrodef{vl}[VL]{vision-language}
\acrodef{vla}[VLA]{vision-language-action}
\acrodef{llm}[LLM]{large language model}
\acrodef{vlm}[VLM]{vision-language model}
\acrodef{cot}[CoT]{Chain-of-Thought}

\acrodef{wam}[WAM]{world-action model}
\acrodef{vld}[VLD]{visual latent dynamics}
\acrodef{vae}[VAE]{variational autoencoder}
\acrodef{dit}[DiT]{diffusion transformer}
\acrodef{mot}[MoT]{mixture-of-transformers}
\acrodef{ff}[FF]{feedforward}
\acrodef{eef}[EEF]{end-effector}
\acrodef{ema}[EMA]{exponential moving average}

\definecolor{cvprblue}{rgb}{0.21,0.49,0.74}
\usepackage[pagebackref,breaklinks,colorlinks,allcolors=cvprblue]{hyperref}

\def\confName{CVPR}
\def\confYear{2027}

\title{Beyond Generative Modeling: \\ Harnessing Visual Latent Dynamics for Action Learning}

\newcommand{\corrauthor}{\ding{41}}
\author{%
{\normalsize
Jiangyong Huang\textsuperscript{\textbf{1},2,3}\hspace{.4em}%
Yubin Hu\textsuperscript{1,\textdagger}\hspace{.4em}%
Mengya Liu\textsuperscript{3}\hspace{.4em}%
Song-Chun Zhu\textsuperscript{2,3}\hspace{.4em}%
Baoxiong Jia\textsuperscript{3}\hspace{.4em}%
Siyuan Huang\textsuperscript{3,\corrauthor}\hspace{.4em}%
Nan Xue\textsuperscript{1,\corrauthor}}\\
{\small \textsuperscript{1}Robbyant\quad
\textsuperscript{2}Peking University\quad
\textsuperscript{3}State Key Laboratory of General Artificial Intelligence, BIGAI}\\
{\footnotesize \textsuperscript{\textdagger}Project lead\quad
\textsuperscript{\corrauthor}Corresponding authors\qquad
Project page: \url{https://robbyant-research.github.io/VLD-WAM}}
}

\makeatletter
\patchcmd{\@maketitle}{\vspace*{12pt}}{\vspace*{0pt}}{}{\PackageError{vldwam}{Could not compact author-teaser spacing}{Check the CVPR title definition.}}
\patchcmd{\@maketitle}{\vskip .5em}{\vskip 0pt}{}{\PackageError{vldwam}{Could not compact author spacing}{Check the CVPR title definition.}}
\patchcmd{\@maketitle}{\vspace*{24pt}}{\vspace*{12pt}}{}{\PackageError{vldwam}{Could not adjust title-author spacing}{Check the CVPR title definition.}}
\apptocmd{\@maketitle}{%
  \begin{minipage}{\textwidth}
    \captionsetup{type=figure,skip=4pt}
    \centering
    \includegraphics[width=\linewidth]{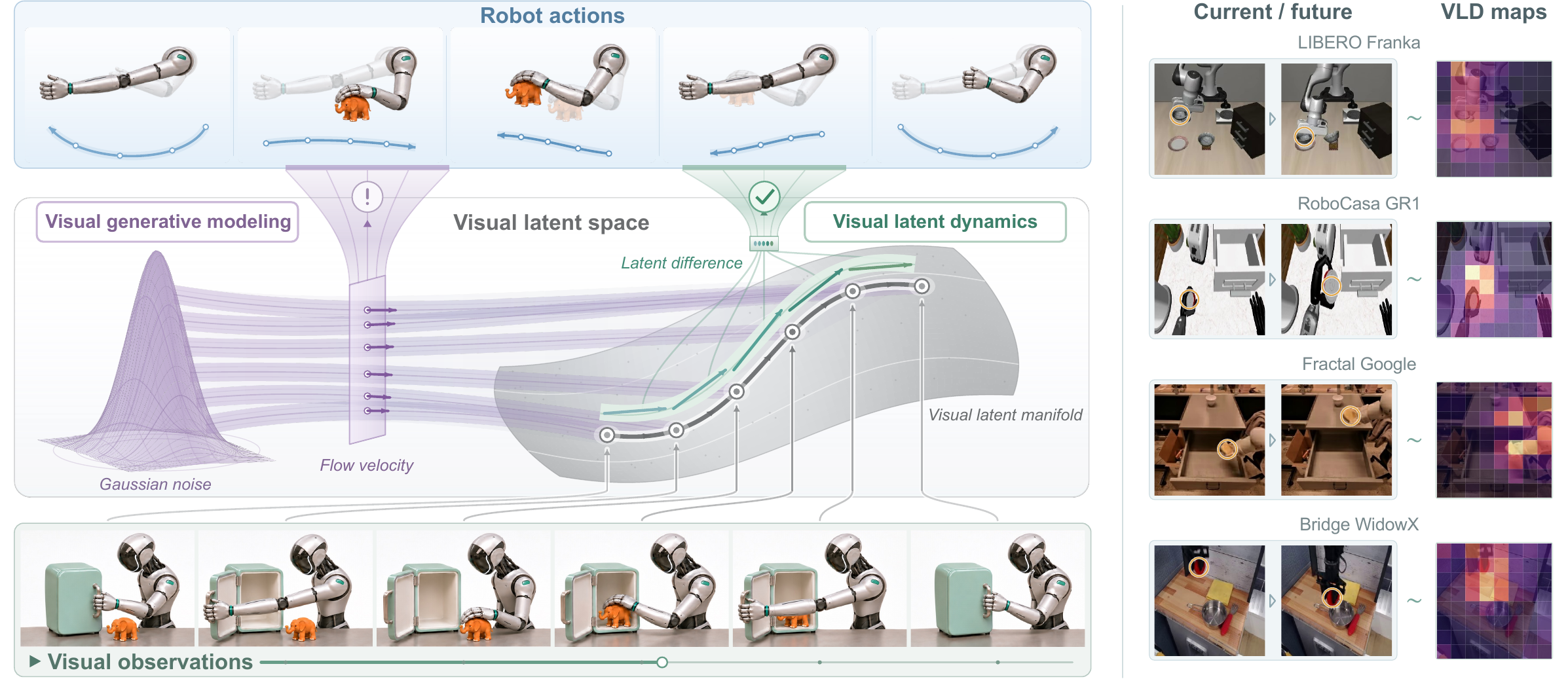}
    \caption{\textbf{Visual latent dynamics (VLD) bridge visual observations and robot actions.} Generative WAMs guide action learning with noise-to-clean flow velocities, which do not inherently align with robot actions. VLD instead captures temporal differences between clean visual latents, providing more action-relevant guidance. Right: VLD maps highlight motion-related changes across diverse robot datasets.}
    \label{fig:teaser}
  \end{minipage}\par\vspace{8pt}
}{}{\PackageError{vldwam}{Could not insert teaser into title block}{Check the CVPR title definition.}}
\makeatother

\patchcmd{\abstract}{\vspace*{12pt}}{\vspace*{6pt}}{}{}

\begin{document}
\maketitle
\begin{NoHyper}
  \renewcommand{\thefootnote}{\textbf{1}}
  \footnotetext{This work was done during an internship at Robbyant.}
\end{NoHyper}
\begin{abstract}
\Acp{wam} seek to improve robot policies by generating future observations, but visual generative modeling is computationally costly and targets flow velocities along denoising trajectories rather than environmental changes relevant to robot actions.
We therefore argue for directly learning visual latent dynamics (VLD), defined as feature differences across video frames in visual latent space.
In this work, we propose \model{}, featuring a feedforward visual stream that predicts VLD without denoising and guides robot action learning.
A frozen visual teacher supplies the visual stream with current-frame features as inputs and cross-frame feature differences as prediction targets.
\model{} achieves strong performance across four manipulation benchmarks, including 82.2\% success on RoboCasa-GR1 and 85.7\% on LIBERO-Plus.
Our analyses show that VLD outperforms current or future features as a prediction target, while feedforward prediction outperforms visual denoising as a modeling strategy.
We also find that non-generative visual teachers rival generative VAEs and that, using the same VAE latents, our policy outperforms a large pretrained generative backbone.
These results highlight VLD as a promising alternative to visual generative modeling for robot action learning.
\end{abstract}

\acresetall %
\vspace{-12pt} %
\section{Introduction}
\label{sec:1_introduction}

Developing embodied intelligence that can perceive environments and follow instructions to interact with the world is a longstanding goal in the community.
\Ac{vla} models have made substantial progress towards this goal~\citep{kim2024openvla,black2025pi0,bjorck2025gr00t}, yet learning actions directly from observations and instructions remains challenging.
Recent \acp{wam} offer a promising direction by learning to predict how the world evolves alongside robot actions~\citep{zhu2025uwm,kim2026cosmospolicy}.
However, current generative \acp{wam} face two key limitations: high computational costs from visual generation~\citep{ye2026dreamzero,li2026lingbotva} and limited visual-action synergy, as visual generation does not necessarily yield useful representations for action learning~\citep{zhang2026world}.
This raises a central question: \emph{how can we efficiently learn world dynamics that effectively support robot action learning?}

We posit that these limitations stem in part from visual generative modeling: iterative denoising requires repeated forward passes, while generative flow velocities are not directly aligned with world dynamics relevant to action learning.
As illustrated in \cref{fig:teaser}, these velocities describe transport from noise distribution to visual latent manifold along \emph{noise time}~\citep{lipman2023flow}, whereas world dynamics describe how the environment changes across \emph{physical time}.
Despite predicting future observations, generative modeling does not directly target physical-time change, potentially limiting its guidance for action learning.

We argue that directly modeling visual change across physical time can provide more effective guidance for action learning.
We represent this change as feature differences across frames in visual latent space, termed \emph{\ac{vld}}, and predict it in a feedforward manner.
\ac{vld} suppresses shared visual content and concentrates on temporal visual change, addressing both aforementioned limitations: feedforward modeling improves efficiency over denoising, while latent differences directly capture motion information that is more compatible with action learning.

We introduce \model{}, which jointly learns visual latent dynamics and robot actions within a unified \ac{mot} policy.
A frozen visual teacher provides current latent features as policy inputs and latent differences as dynamics targets, while a pretrained \ac{vlm} encodes observations and instructions as semantic context.
Unlike the generative models commonly adopted in \acp{wam}, we employ a non-generative visual teacher, LingBot-Vision~\citep{fu2026vision}.
In the \ac{mot} architecture, a visual stream predicts \ac{vld} through feedforward computation, and an action stream attends to the \ac{vld} representation to predict actions through flow matching.
Future frames are involved for \ac{vld} learning only during training, while clean-context prefill accelerates inference.
Altogether, \model{} is designed to efficiently harness \acl{vld} for action learning while bypassing visual generative modeling.

Experimental results demonstrate \model{}'s strong manipulation performance, including 82.2\% success on RoboCasa-GR1~\citep{bjorck2025gr00t}, 77.1/74.0 on Simpler-Env~\citep{li2025evaluating}, 98.4\% on LIBERO~\citep{liu2023libero}, and 85.7\% on LIBERO-Plus~\citep{fei2026libero}.
Our analyses show that dynamics supervision improves policy performance, latent-difference prediction outperforms current or future prediction, and feedforward modeling outperforms visual denoising.
Non-generative visual teachers are competitive with generative VAEs. Furthermore, a compact \model{} policy on VAE latents outperforms a \ac{mot} policy based on a large pretrained \ac{dit} with visual denoising~\citep{bfl2025flux2}.
Together, these findings support visual latent dynamics as a promising alternative to visual generative modeling for robot action learning.

\section{Related Work}
\label{sec:2_related}

\paragraph{Vision-language-action models.}
Early work sought to handle robotic tasks through high-level planning with pretrained \acp{vlm}~\citep{driess2023palm,ahn2023saycan,huang2023inner,liang2023code}, before training on robot-action data enabled end-to-end low-level control~\citep{brohan2023rt1,brohan2023rt2,li2024roboflamingo,team2024octo}.
OpenVLA~\citep{kim2024openvla,kim2025openvlaoft} and $\pi_0$~\citep{black2025pi0} established widely adopted practices for \ac{vla} adaptation and action prediction.
Further developments explore expressive action modeling~\citep{li2024cogact,liu2025rdt1b,wen2025dexvla,liang2026discrete}, efficient adaptation and inference~\citep{pertsch2025fast,driess2025knowledgeinsulation,shukor2025smolvla,ye2026starvla,wang2026vlaadapter,li2025cogvla}, spatial-temporal grounding~\citep{qu2025spatialvla,huang2024leo,zhen20243dvla,li2026pointvla,zheng2025tracevla,li2026spatial}, and explicit reasoning~\citep{belkhale2024rth,zawalski2024ecot,shi2025hirobot,zhao2025cotvla,lee2026molmoact,huang2025thinkact}.
Broader datasets and benchmarks~\citep{ebert2022bridge,gong2023arnold,khazatsky2024droid,collaboration2024oxe,bu2025agibotworld} also support scaling~\citep{wu2026lingbotvla,yuan2026qwenrobotmanip,team2026xiaomi} and generalization across tasks and embodiments~\citep{zheng2026xvla,wang2026qwenvla,team2025gemini,zhai2025igniting,yang2026abotm0}.
Recent foundation models further leverage heterogeneous training data to broaden generalization~\citep{black2025pi05,ai2026pi07,bjorck2025gr00t}.
These advances primarily address semantic grounding and action modeling, leaving visual world dynamics underexplored.
We complement these advances by learning temporal changes in visual latent representations from video, providing efficient dynamics supervision for robot action learning.

\paragraph{Generative world-action models.}
Early work used video prediction for robot planning~\citep{finn2017deep,ebert2018visual}, followed by language-conditioned video plans and image subgoals~\citep{du2023unipi,black2024susie,du2024video,guo2024prediction}.
Subsequent approaches integrated future-frame generation into policy learning through generative pretraining~\citep{wu2024gr1,cheang2024gr2}, video-conditioned action prediction~\citep{wen2024vidman,hu2025vpp,guo2026vpp2}, and video-action joint modeling~\citep{zhu2025uwm,li2025uva,shen2025videovla}.
Advances in video generative models~\citep{peebles2023dit,wan2025wan,agarwal2025cosmos} enabled the integration of video priors into action prediction~\citep{liang2025video,bi2026motus,li2026lingbotva,kim2026cosmospolicy,pai2026mimicvideo,cen2026worldvla,feng2025vidar,ye2026dreamzero,ma2026dit4dit,zhang2026world,wang2026openwam}, alongside robot data synthesis~\citep{bharadhwaj2025gen2act,jang2025dreamgen,liao2026genieenvisioner}.
However, generative \acp{wam} incur substantial computational costs~\citep{ni2026gigaworld,cai2026ahawam}.
To address this, Fast-WAM series~\citep{yuan2026fastwam,ma2026fasterwam,zhao2026fasterwam} reduce video generation during action inference; ImageWAM~\citep{zhang2026imagewam} replaces video generation with endpoint-image prediction; NowWAM~\citep{wang2026nowwam} denoises current observations instead of predicting future frames.
These advances reduce generation overhead but retain generative visual objectives, which can be suboptimal for action learning.
We instead adopt feedforward prediction of visual latent changes to guide action learning, eliminating the cost of visual denoising and sampling.

\paragraph{Latent action and predictive modeling.}
In contrast to \acp{wam}, this direction targets action-relevant representations of world transitions.
Early latent world models encoded these transitions in compact state spaces for planning and policy learning~\citep{hafner2019planet,hafner2020dreamer,hafner2021dreamerv2,hansen2022tdmpc}.
Learning from videos without action labels further motivates inferring latent actions from observations, enabling policy pretraining and controllable world modeling~\citep{edwards2019ilpo,schmidt2024lapo,ye2025lapa,chen2025moto,bu2025univla,bruce2024genie,garrido2026learning,gao2025adaworld}.
Further work strengthens action relevance, controllability, and transferability~\citep{bharadhwaj2024track2act,liang2026clam,yang2026como,zhang2026clap,klepach2026object,nikulin2025latent,bu2026laof,fan2026xr1,chen2024igor,chen2026villax,wang2026unified,zhang2026defi,gao2026dreamdojo,liu2026lara,zhang2025latent,kachaev2026dontblindyourvla,song2026reconvla,lin2026pixels}.
Pretrained visual spaces also provide targets for learning predictive representations~\citep{zhou2025dinowm,assran2025vjepa2}, which support action learning through future-feature supervision and latent conditioning~\citep{tian2025seer,yang2026mantis,su2026worldguidance,liu2026last0,lin2026hifvla,zhong2026flowvla,zhang2025dreamvla,lyu2025dywa,zhang2026unicod,luo2026beingh07,cen2026rynnvla002,won2026dual,zheng2025flare,lyu2026lda,miao2026jepavla,lin2026jepawam,yan2026robustwam,zhang2026vjepapolicy,zhang2026vision}.
For example, VLA-JEPA~\citep{sun2026vlajepa} learns a latent world model in pretrained visual space; DIAL~\citep{chen2026dial} uses latent foresight to condition inverse dynamics; LaWAM~\citep{chen2026lawam} derives visual subgoals from a latent-action decoder.
In contrast, we model latent feature differences rather than future states, focusing on motion-related changes.
With a coupled \ac{mot} policy, we avoid standalone dynamics modules and adopt a unified \ac{wam}-style architecture for better dynamics-action synergy.

\section{Method}
\label{sec:3_method}

\begin{figure*}[t!]
    \centering
    \captionsetup{skip=4pt}
    \includegraphics[width=\linewidth]{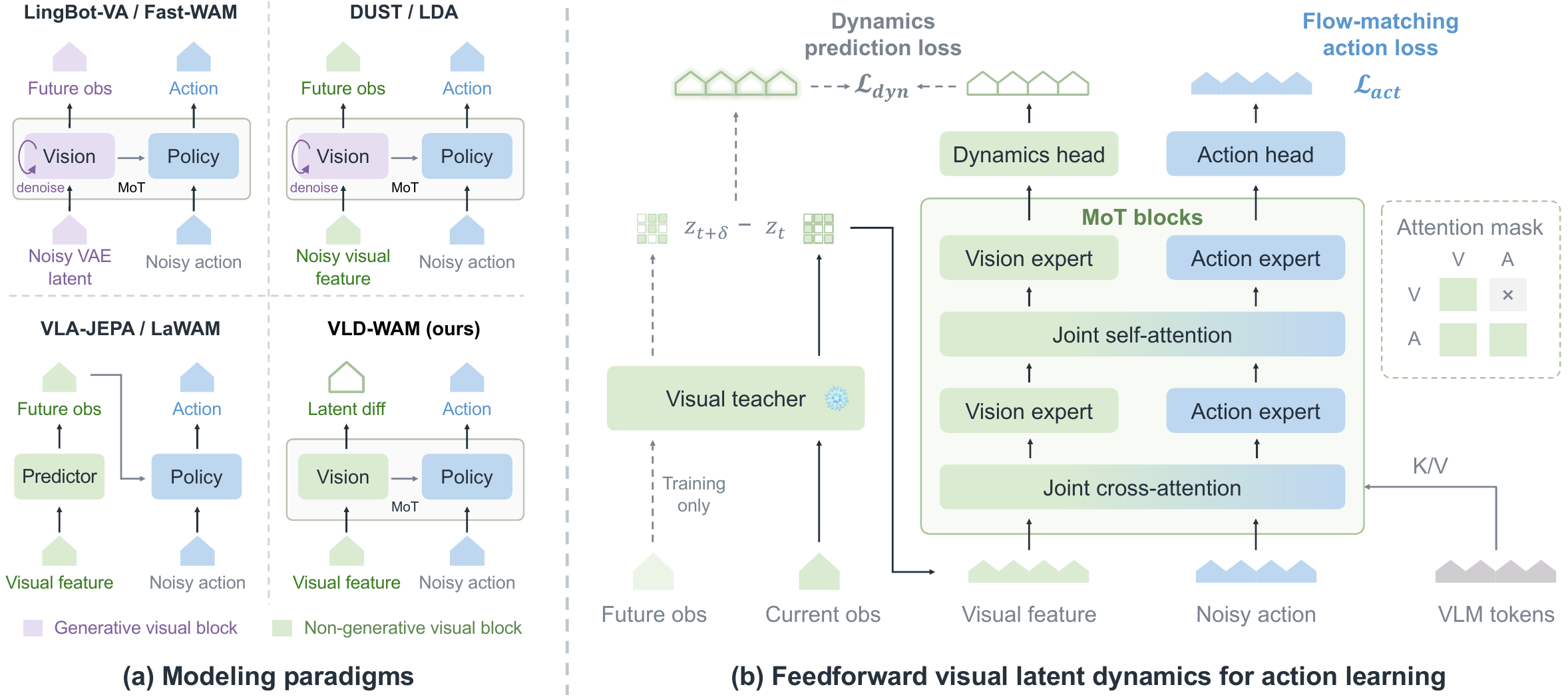}
    \caption{\textbf{Modeling paradigms and \model{} architecture.}
    (a) \model{} couples feedforward latent-difference prediction with action learning, in contrast to visual denoising or future-feature prediction.
    (b) A frozen visual teacher provides current features and latent differences.
    The vision and action streams interact via masked joint attention, with cross-attention preceding self-attention as in GR00T-style DiT~\citep{bjorck2025gr00t}. Separate heads predict latent differences and action flow velocities. Future observations are used only during training.}
    \label{fig:model}
\end{figure*}

\subsection{Overview}
\label{sec:method_overview}

We study the modeling of \acf{vld} for language-conditioned robot manipulation.
At physical time $t$, let $o_t=\{o_t^v\}_{v=1}^{V}$ denote observations from $V$ camera views, $\ell$ a language instruction, and $s_t$ an optional proprioceptive state.
The policy predicts an action chunk $A_t=(a_t,\ldots,a_{t+H-1})$ of length $H$.
As shown in \cref{fig:model}, \model{} couples feedforward prediction of visual feature changes with flow-matching action learning within an \ac{mot} policy.
A frozen visual teacher provides current features as policy inputs and latent differences as training targets.
A pretrained \ac{vlm} encodes current observation and instruction to provide semantic context for both streams.
The vision stream learns to predict latent differences, while the action stream extracts latent dynamics through masked joint attention to predict action flow velocities.

\paragraph{Why feedforward visual dynamics?}
Visual denoising and world dynamics describe changes along different axes, as shown in \cref{fig:teaser}.
Let $z_t^\tau$ denote a visual latent at physical time $t$ and noise time $\tau$, with $z_t^1$ denoting its clean counterpart.
Under a flow-matching formulation, the visual denoiser learns a transport velocity $\partial_\tau z_t^\tau$ along a generative trajectory, moving from noise towards the clean latent distribution at fixed physical time $t$.
In contrast, we expose action learning to feature changes across physical time, characterized locally by $\partial_t z_t^1$.
The distinction is:
\begin{itemize}
    \setlength{\itemsep}{2pt}
    \setlength{\parskip}{0pt}
    \item $\partial_\tau z_t^\tau$: latent change across \emph{noise time} $\tau$, along a generative flow trajectory at a fixed physical timestamp $t$.
    \item $\partial_t z_t^1 \overset{\mathrm{approx.}}{\propto} z_{t+\delta}^1-z_t^1$: latent change across \emph{physical time} $t$, in clean latent space.
\end{itemize}
We use the latent difference $z_{t+\delta}^1-z_t^1$ for supervision as a finite measure of physical-time feature change over an interval $\delta$ aligned with the action horizon $H$.
Denoising representations can encode dynamics, but their explicit objective is to reverse corruption.
We instead predict physical-time latent changes in a feedforward pass and couple them to action learning within the policy.
This formulation targets feature differences in visual latent space, \ie, \acf{vld}, eliminating visual denoising or sampling while retaining flow matching for actions.
\Cref{sec:analyses} compares feedforward prediction with visual denoising and latent-difference targets with future-feature targets.

\subsection{Visual Latent Dynamics}
\label{sec:method_targets}

We supervise visual latent dynamics through feature differences between current and future observations, computed independently for each camera view.
For clarity, we omit the view index $v$ and the clean-latent superscript $1$.
Let $E$ be a frozen visual teacher, with features pooled to a common grid of $K$ positions and $D$ channels, so that $z_t=E(o_t)\in\mathbb{R}^{K\times D}$.
For a temporal offset $\delta$ aligned with the action horizon, the target is defined as:
\begin{equation}
    d_t=\operatorname{sg}\!\left[E(o_{t+\delta})-E(o_t)\right],
    \label{eq:dynamics_target}
\end{equation}
where $\operatorname{sg}$ denotes stop-gradient.
The difference suppresses similar features across two frames and emphasizes temporal change, without requiring image reconstruction or motion annotations.
For video-based teachers, the target follows the teacher's temporal representation, while current features are extracted without access to future information.

Given the current features from the visual teacher and semantic context from the \ac{vlm}, the DiT learns hidden representations $h_t^{\mathrm{dyn}}$ from which a projection head $P$ directly predicts the latent difference:
\begin{equation}
    \hat d_t=P(h_t^{\mathrm{dyn}})\in\mathbb{R}^{K\times D}.
    \label{eq:dynamics_prediction}
\end{equation}
These dynamics-supervised representations also condition action learning, as described in \cref{sec:method_coupling}.
We supervise the dynamics with a hybrid objective: Smooth-L1 regression constrains feature values, while cosine alignment constrains the feature direction in latent space.
Omitting $t$ for clarity, the per-view loss is:
\begin{equation}
    \begin{split}
    \mathcal L_{\mathrm{dyn}}={}&\frac{1}{KD}\sum_{k,c}
        \operatorname{SmoothL1}(\hat d_{k,c},d_{k,c})\\
        &+\lambda_{\cos}\sum_k w_k
        \left[1-\cos(\hat d_k,d_k)\right],
    \end{split}
    \label{eq:dynamics_loss}
\end{equation}
where $k$ and $c$ index grid positions and feature channels, and $\lambda_{\cos}$ balances the two terms.
We weight cosine alignment by the squared $\ell_2$-norm of ground-truth latent differences:
\begin{equation}
    w_k=\frac{\|d_k\|_2^2}{\max(\sum_{r=1}^{K}\|d_r\|_2^2,\eta)},
\end{equation}
with $\eta>0$ for numerical stability.
Cosine similarity is also stabilized by clamping feature norms away from zero.
This weighting emphasizes positions with larger latent differences, downweighting nearly unchanged positions where the cosine objective is less informative.
Smooth-L1 regression supervises the entire grid, including positions with little change.
For training, we average the per-view losses over all valid views in the batch.

\subsection{Coupled Dynamics-Action Learning}
\label{sec:method_coupling}

\paragraph{Policy architecture.}
We couple the prediction of visual latent dynamics and action in a \ac{dit} policy with a \ac{mot} backbone, as shown in \cref{fig:model}.
The input sequence concatenates current teacher features, optional state tokens, and noisy action tokens.
The vision expert processes the visual tokens, while the action expert processes state and action tokens.
A pretrained \ac{vlm} encodes current observations and the instruction with query tokens, whose output features provide cross-attention keys and values for both DiT streams.
Following GR00T-style DiT~\citep{bjorck2025gr00t}, the policy comprises interleaved cross-attention and self-attention layers.
The two streams concatenate their tokens for joint masked attention but use separate feedforward networks to accommodate heterogeneous modeling.

\paragraph{Clean visual stream and masked attention.}
Only action tokens are corrupted by noise and conditioned on the flow time $\tau$.
Visual tokens and optional state tokens form the clean context and receive no flow-time modulation.
Clean-context tokens attend only to one another, while action tokens attend to both clean-context and action tokens.
The V/A mask in \cref{fig:model} illustrates this visibility pattern, with optional state tokens omitted for clarity.
This asymmetry prevents the clean context from being distracted by noisy action tokens, while allowing action learning to use dynamics representations.
The dynamics head $P$ in \cref{eq:dynamics_prediction} helps supervise hidden states of the DiT visual stream and thereby facilitates action prediction.
Unlike a dual-stream denoising formulation, our visual stream neither receives a corrupted future latent nor follows a noise schedule.
Instead, it predicts physical-time latent dynamics directly from clean context.

\paragraph{Action flow matching.}
For clarity, we omit the physical-time subscript $t$ from the action chunk $A_t$ below.
Let $A$ be a normalized robot action chunk and $\epsilon\sim\mathcal N(0,I)$ be Gaussian noise.
At a sampled flow time $\tau\in[0,1]$, we interpolate between noise and the demonstration:
\begin{equation}
    A^\tau=(1-\tau)\epsilon+\tau A,\qquad u=A-\epsilon.
\end{equation}
Conditioned on current observations $o_t$, instruction $\ell$, and optional state $s_t$, the action stream predicts a velocity $v_\theta$ with the following objective:
\begin{equation}
    \mathcal L_{\mathrm{act}}=
    \mathbb{E}\!\left[\|v_\theta(A^\tau,\tau;o_t,\ell,s_t)-u\|^2\right].
    \label{eq:action_loss}
\end{equation}
The squared error is averaged excluding padding.
We jointly optimize the prediction of action and latent dynamics:
\begin{equation}
    \mathcal L=
    \mathcal L_{\mathrm{act}}+\lambda_{\mathrm{dyn}}\mathcal L_{\mathrm{dyn}},
    \label{eq:posttrain_loss}
\end{equation}
where $\lambda_{\mathrm{dyn}}$ controls the contribution of dynamics loss.
The objectives are coupled through the DiT visual stream.

\paragraph{Inference with clean-context prefill.}
Starting from $A^0\sim\mathcal N(0,I)$, we integrate the action velocity with $N$ uniform Euler steps:
\begin{equation}
    A^{(n+1)/N}=A^{n/N}+\frac{1}{N}
    v_\theta(A^{n/N},n/N;o_t,\ell,s_t),
    \label{eq:action_sampling}
\end{equation}
for $n=0,\ldots,N-1$.
The visual pathway remains active, but neither future teacher features nor the dynamics head is needed.
Feedforward dynamics prediction therefore coexists with iterative action prediction.
The first action iteration computes and caches the clean visual (and optional state) keys and values at each self-attention layer.
Subsequent steps update only action tokens using these caches.
This reuse eliminates repeated context computation across action steps.
Caches are rebuilt for each new observation.

\section{Experiments}
\label{sec:4_experiment}

\subsection{Experimental Setup}

\paragraph{Model implementation.}
\model{} comprises Qwen3-VL-2B~\citep{bai2025qwen3vl}, a frozen LingBot-Vision teacher~\citep{fu2026vision}, and a GR00T-style DiT~\citep{bjorck2025gr00t}.
Teacher features are pooled to an $8\times8$ grid ($K=64$) per view.
We instantiate the policy as DiT-B (180M) or DiT-L (670M), yielding complete models of approximately 2.6B and 3.1B parameters, respectively.

\paragraph{Benchmarks.}
We select four complementary benchmarks to study task performance, robustness, and manipulation across embodiments.
Our primary benchmark, RoboCasa-GR1~\citep{bjorck2025gr00t}, tests humanoid upper-body manipulation across six articulated-object and 18 pick-and-place tasks. It includes 100-demo and 1000-demo training to study performance at different data budgets.
Simpler-Env~\citep{li2025evaluating} evaluates policies learned from real-world demonstrations on simulated Google and WidowX robots, extending the study to two additional embodiments.
LIBERO~\citep{liu2023libero} evaluates spatial, object, and goal generalization and long-horizon manipulation through its Spatial, Object, Goal, and Long suites.
LIBERO-Plus~\citep{fei2026libero} probes robustness under seven categories of visual, language, and environmental perturbations.

\paragraph{Training.}
We directly train on the target robot demonstrations without additional pretraining.
For RoboCasa-GR1, we follow DIAL~\citep{chen2026dial}, using 100 or 1000 demonstrations per task and augmenting 29D joint actions with 18D wrist end-effector poses.
All 47D actions are trained, while only the 29D joint actions are executed.
For Simpler-Env and LIBERO, we follow the training data setup of VLA-JEPA~\citep{sun2026vlajepa}, using an equal mixture of Fractal~\citep{brohan2023rt1} and Bridge~\citep{walke2023bridgedata} demonstrations and LIBERO demonstrations, respectively.
We jointly optimize action flow matching and feedforward dynamics modeling, with a dynamics loss weight $\lambda_\mathrm{dyn}$ of $0.5$.
We use AdamW~\citep{loshchilov2019decoupled} with learning rates of $1\times 10^{-4}$ for the policy and $1\times 10^{-5}$ for the \ac{vlm}, a cosine schedule with $5\%$ warmup updates, and a global batch size of 256 across 8 GPUs.
We train for 40k steps on the 100-demo RoboCasa-GR1 setting, Simpler-Env, and LIBERO, and for 160k steps on the 1000-demo RoboCasa-GR1 setting.

\paragraph{Evaluation.}
For Simpler-Env, we report results under the visual-matching setting. We evaluate the LIBERO-trained model on both LIBERO and LIBERO-Plus.
We report success rates respecting each benchmark's protocol and metrics, with suite or task-group breakdowns where available.

\subsection{Main Results}

\begin{table}[!t]
\centering
\captionsetup{skip=4pt}
\caption{\textbf{RoboCasa-GR1 success rates (\%).} Results are grouped according to 100 or 1000 training demonstrations per task. ``Art.'' and ``PnP'' denote articulated-object and pick-and-place tasks, respectively. Citations identify reporting sources. \resultranklegend{}}
\label{tab:robocasa-gr1}
\small
\newcommand{\vlddashrule}{\noalign{%
  \vskip\aboverulesep
  \hbox to \columnwidth{\leaders\hbox{\kern1.5pt\vrule width 3pt height 0.3pt\kern1.5pt}\hfill}%
  \vskip\belowrulesep}}
\setlength{\tabcolsep}{3pt}
\begin{tabular*}{\columnwidth}{@{\extracolsep{\fill}}lrrr@{}}
\toprule
Method & Art. (6) & PnP (18) & \textbf{Overall (24)} \\
\midrule
\multicolumn{4}{l}{\textit{100-demo training}} \\
FLARE (Qwen2.5)~\citep{chen2026dial} & \resultsecond{64.7} & 47.7 & 51.9 \\
DIAL~\citep{chen2026dial} & \resultbest{65.3} & 56.0 & 58.3 \\
Fast-WAM~\citep{wang2026nowwam} & -- & -- & 56.0 \\
NowWAM~\citep{wang2026nowwam} & -- & -- & 64.9 \\
\vlddashrule
\model{} (\acs*{dit}-B) & 60.7 & \resultsecond{70.7} & \resultsecond{68.2} \\
\model{} (\acs*{dit}-L) & 63.7 & \resultbest{75.2} & \resultbest{72.3} \\
\midrule
\multicolumn{4}{l}{\textit{1000-demo training}} \\
$\pi_0$~\citep{won2026dual} & 34.3 & 20.8 & 24.2 \\
DUST~\citep{won2026dual} & 41.3 & 42.2 & 42.0 \\
UWM~\citep{chen2026dial} & 38.4 & 30.1 & 29.5 \\
Diffusion Policy~\citep{chen2026dial} & 50.1 & 40.4 & 40.9 \\
GR00T N1.6~\citep{chen2026dial} & 24.2 & 55.4 & 47.6 \\
OFT (Qwen3)~\citep{chen2026dial} & 43.7 & 50.4 & 48.8 \\
FLARE~\citep{chen2026dial} & 51.3 & 58.2 & 55.0 \\
LDA-1B~\citep{lyu2026lda} & 56.3 & 55.1 & 55.4 \\
DIAL~\citep{chen2026dial} & \resultbest{74.3} & 68.9 & 70.2 \\
\vlddashrule
\model{} (\acs*{dit}-B) & \resultsecond{73.3} & \resultsecond{82.8} & \resultsecond{80.4} \\
\model{} (\acs*{dit}-L) & 72.3 & \resultbest{85.4} & \resultbest{82.2} \\
\bottomrule
\end{tabular*}
\end{table}

\begin{table*}[t!]
\centering
\captionsetup{skip=4pt}
\caption{\textbf{Simpler-Env success rates (\%) under visual-matching setting.} Each embodiment has
four task columns and a separately reported average.
Citations indicate reporting sources. \resultranklegend}
\label{tab:simpler}
\small
\setlength{\tabcolsep}{3.5pt}
\begin{tabular*}{\textwidth}{@{\extracolsep{\fill}}lrrrrrrrrrr@{}}
\toprule
\multirow{2}{*}[-2pt]{Method} & \multicolumn{5}{c}{Google Robot} & \multicolumn{5}{c}{WidowX Robot} \\
\cmidrule(lr){2-6}\cmidrule(l){7-11}
& Pick & Move & Drawer & Place & \textbf{Avg.} & Spoon & Carrot & Block & Eggplant & \textbf{Avg.} \\
\midrule
OpenVLA~\citep{shen2025videovla} & 18.0 & 56.3 & 63.0 & 0.0 & 34.3 & 4.2 & 0.0 & 0.0 & 12.5 & 4.2 \\
SpatialVLA~\citep{shen2025videovla} & 81.0 & 69.6 & 59.3 & 8.3 & 54.6 & 20.8 & 20.8 & 25.0 & 70.8 & 34.4 \\
$\pi_0$~\citep{shen2025videovla} & 84.0 & 55.8 & 34.3 & 31.5 & 51.4 & 29.2 & \resultsecond{62.5} & 29.2 & \resultsecond{91.6} & 53.1 \\
CogACT~\citep{shen2025videovla} & 91.3 & \resultbest{85.0} & \resultbest{71.8} & 52.7 & 75.2 & 71.7 & 50.8 & 15.0 & 67.5 & 51.3 \\
VideoVLA~\citep{shen2025videovla} & 92.3 & \resultsecond{82.9} & 66.2 & 50.9 & 73.1 & 75.0 & 20.8 & \resultsecond{45.8} & 70.8 & 53.1 \\
VLA-JEPA~\citep{sun2026vlajepa} & 88.3 & 64.1 & 59.3 & 49.1 & 65.2 & 75.0 & \resultbest{70.8} & 12.5 & 70.8 & 57.3 \\
villa-X~\citep{chen2026villax} & \resultbest{98.7} & 75.0 & 59.3 & -- & -- & 77.9 & 46.3 & \resultbest{61.3} & 64.6 & 62.5 \\
\midrule
\model{} (\acs*{dit}-B) & \resultsecond{95.3} & 75.4 & \resultsecond{68.5} & \resultsecond{90.7} & \resultbest{82.5} & \resultsecond{83.3} & 58.3 & 33.3 & 87.5 & \resultsecond{65.6} \\
\model{} (\acs*{dit}-L) & 91.7 & 62.1 & 63.0 & \resultbest{91.7} & \resultsecond{77.1} & \resultbest{91.7} & \resultbest{70.8} & 33.3 & \resultbest{100.0} & \resultbest{74.0} \\
\bottomrule
\end{tabular*}
\end{table*}

\paragraph{RoboCasa-GR1.}
\model{} achieves the strongest overall results at both demonstration budgets in \cref{tab:robocasa-gr1}.
With 100 training demonstrations per task, DiT-B and DiT-L reach 68.2\% and 72.3\%, exceeding NowWAM by 3.3 and 7.4 points, respectively.
With 1000 demonstrations, they reach 80.4\% and 82.2\%, improving over DIAL by 10.2 and 12.0 points.
The advantage is concentrated in pick-and-place manipulation: DiT-L exceeds DIAL by 19.2 points in the 100-demo setting and 16.5 points in the 1000-demo setting.
Increasing policy capacity improves overall success at both data budgets.
Together, these results support the effectiveness of latent dynamics supervision for humanoid manipulation, particularly object transport and placement.

\paragraph{Simpler-Env.}
\model{} achieves the highest reported average on both embodiments in \cref{tab:simpler}.
On Google Robot, DiT-B reaches 82.5\%, improving over CogACT and VideoVLA by 7.3 and 9.4 points, respectively.
The largest advantage is on Place: our variants achieve 90.7\% and 91.7\%, compared with 52.7\% for the strongest listed baseline.
On WidowX Robot, DiT-L reaches 74.0\%, exceeding villa-X by 11.5 points and VLA-JEPA by 16.7 points. Notably, it attains 91.7\% on Spoon and 100.0\% on Eggplant.
The gains vary across tasks and model scales: villa-X remains stronger on Block, while scaling from DiT-B to DiT-L reduces average success on Google Robot from 82.5\% to 77.1\% but improves it on WidowX Robot from 65.6\% to 74.0\%.
We conjecture that this variation reflects task heterogeneity and differences between the Fractal and Bridge data distributions, which may bias the higher-capacity policy toward Bridge behaviors and favor WidowX performance.
Overall, these results demonstrate the effectiveness of \model{} across both embodiments.

\paragraph{LIBERO and LIBERO-Plus.}
As shown in \cref{tab:libero-combined}, both \model{} variants reach 98.4\% average success on LIBERO, matching ImageWAM and NowWAM and exceeding VLA-JEPA by 1.2 percentage points.
On LIBERO-Plus, scaling from DiT-B to DiT-L raises overall success from 82.1\% to 85.7\%.
DiT-L exceeds ImageWAM and VLA-JEPA by 2.6 and 6.2 percentage points overall, while trailing NowWAM (87.7\%) by 2.0 points.
These results indicate that visual latent dynamics learning achieves competitive task performance and robustness.
Full suite and perturbation breakdowns are deferred to \supp.

\begin{table}[!t]
\centering
\captionsetup{skip=4pt}
\caption{\textbf{LIBERO and LIBERO-Plus overall success rates (\%).} More detailed results are deferred to \supp due to space constraints. Citations indicate reporting sources. \resultranklegend}
\label{tab:libero-combined}
\small
\setlength{\tabcolsep}{4pt}
\begin{tabular*}{\columnwidth}{@{\extracolsep{\fill}}lrr@{}}
\toprule
Method & LIBERO & LIBERO-Plus \\
\midrule
$\pi_0$~\citep{sun2026vlajepa} & 94.2 & 53.6  \\
OpenVLA-OFT~\citep{sun2026vlajepa} & 97.1 & 69.6  \\
VLA-JEPA~\citep{sun2026vlajepa} & 97.2 & 79.5  \\
Fast-WAM~\citep{zhang2026imagewam} & \resultsecond{97.6} & 51.5 \\
ImageWAM~\citep{zhang2026imagewam} & \resultbest{98.4} & 83.1  \\
$\pi_{0.5}$~\citep{wang2026nowwam} & 96.9 & 84.4  \\
NowWAM~\citep{wang2026nowwam} & \resultbest{98.4} & \resultbest{87.7} \\
\midrule
\model{} (\acs*{dit}-B) & \resultbest{98.4} & 82.1  \\
\model{} (\acs*{dit}-L) & \resultbest{98.4} & \resultsecond{85.7}  \\
\bottomrule
\end{tabular*}
\end{table}

\subsection{Analyses}
\label{sec:analyses}

We conduct analyses using \acs*{dit}-B on RoboCasa-GR1 under 100-demo setting to address the following questions:
(1) Does dynamics supervision improve robot policy performance?
(2) Which visual prediction target is most effective?
(3) How does feedforward modeling compare with denoising?
(4) How does the choice of visual teacher affect performance?
(5) What can pretrained DiT contribute?
Finally, we visualize the predicted latent dynamics and evaluate the inference efficiency of \model{}.

\paragraph{Contribution of dynamics supervision.}
We progressively add various components based on a VLA baseline and report their performances in \cref{tab:supervision-targets}. 
Augmenting action targets with wrist end-effector poses raises overall success from 60.8\% to 64.0\%, and adding current teacher features further improves it to 64.8\%.
Dynamics supervision improves policy performance beyond these action and observation augmentations.
Our hybrid \ac{vld} objective reaches 68.2\%, a further gain of 3.4 percentage points, with improvements of 5.4 and 2.8 points on articulated-object and pick-and-place tasks, respectively.
Smooth-L1 regression alone (64.3\%) and cosine alignment alone (65.3\%) yield lower success, supporting the joint use of feature-value and directional alignment for dynamics supervision.

\begin{table}[!t]
\centering
\captionsetup{skip=4pt}
\caption{\textbf{Contribution of dynamics supervision.} Success rates (\%) on RoboCasa-GR1 with 100 demonstrations per task. The upper block augments action targets with wrist end-effector (EEF) poses, then adds current teacher features (Obs.) as inputs. The lower block compares dynamics losses with this action representation and observation input fixed.}
\label{tab:supervision-targets}
\small
\setlength{\tabcolsep}{3pt}
\begin{tabular*}{\columnwidth}{@{\extracolsep{\fill}}lrrr@{}}
\toprule
Configuration & Art. (6) & PnP (18) & \textbf{Overall (24)} \\
\midrule
\acs*{vla} baseline & \textbf{62.3} & 60.3 & 60.8 \\
\quad + wrist EEF & 59.7 & 65.4 & 64.0 \\
\quad + wrist EEF + Obs. & 55.3 & 67.9 & 64.8 \\
\midrule
\quad + Smooth-L1 only & 59.3 & 66.0 & 64.3 \\
\quad + cosine only & 60.7 & 66.9 & 65.3 \\
\quad + hybrid \acs*{vld} & 60.7 & \textbf{70.7} & \textbf{68.2} \\
\bottomrule
\end{tabular*}
\end{table}

\begin{table}[!t]
\centering
\captionsetup{skip=4pt}
\caption{\textbf{Visual prediction targets and modeling objectives.} Success rates (\%) on RoboCasa-GR1 with 100 demonstrations per task. $z_t$ and $z_{t+\delta}$ denote current and future teacher features. By default, visual denoising is used only during training, and action tokens cannot attend to noisy visual tokens. $\dagger$ allows this attention and samples visual latents at inference.}
\label{tab:prediction-objective}
\small
\setlength{\tabcolsep}{3pt}
\begin{tabular*}{\columnwidth}{@{\extracolsep{\fill}}lrrr@{}}
\toprule
Configuration & Art. (6) & PnP (18) & \textbf{Overall (24)} \\
\midrule
\multicolumn{4}{l}{\textit{Feedforward (FF)}} \\
Current $z_t$ & 59.0 & 65.3 & 63.8 \\
Future $z_{t+\delta}$ & \textbf{63.0} & 68.2 & 66.9 \\
Difference $z_{t+\delta}-z_t$ & 60.7 & \textbf{70.7} & \textbf{68.2} \\
\midrule
\multicolumn{4}{l}{\textit{Denoising (DN)}} \\
Future $z_{t+\delta}$ & 60.7 & 66.1 & 64.8 \\
Difference $z_{t+\delta}-z_t$ & 58.7 & 64.0 & 62.7 \\
Difference $z_{t+\delta}-z_t$ $^{\dagger}$ & 56.0 & 65.3 & 63.0 \\
\bottomrule
\end{tabular*}
\end{table}

\paragraph{Visual prediction target.}
We report the performances with various visual prediction targets in \cref{tab:prediction-objective}, which shows that latent difference provides the best target under feedforward setting, achieving 68.2\% overall success compared with 63.8\% for current and 66.9\% for future.
The improvement over future prediction mainly comes from the 18 pick-and-place tasks (70.7\% versus 68.2\%).
Notably, current prediction exhibits a performance drop compared to the baselines (64.0 and 64.8) in \cref{tab:supervision-targets}, highlighting the significance of prediction target under feedforward setting. This also reflects the effectiveness of difference prediction.
Under training-only denoising, however, future denoising outperforms difference denoising by 2.1 points, indicating that the preferred target may depend on the modeling objective.

\paragraph{Feedforward modeling versus denoising.}
For denoising, we introduce additional noisy visual tokens accommodating the prediction target, while retaining current visual features as clean context.
By default, action tokens cannot attend to the noisy visual tokens, making visual denoising a training-only objective with no visual sampling at inference, as in Fast-WAM~\citep{yuan2026fastwam}.
We also evaluate a variant that allows action tokens to attend to noisy visual tokens and samples visual latents at inference ($\dagger$). \cref{tab:prediction-objective} shows that feedforward modeling outperforms training-only denoising for both future prediction and difference prediction, by 2.1 and 5.5 points, respectively.
Allowing attention to noisy visual tokens ($\dagger$) slightly raises difference-denoising performance from 62.7\% to 63.0\%, still 5.2 points below feedforward modeling.
These results underscore feedforward modeling as a better option than denoising for both difference prediction and future prediction.

\begin{figure}[!t]
\centering
\captionsetup{skip=4pt}
\includegraphics[width=\linewidth]{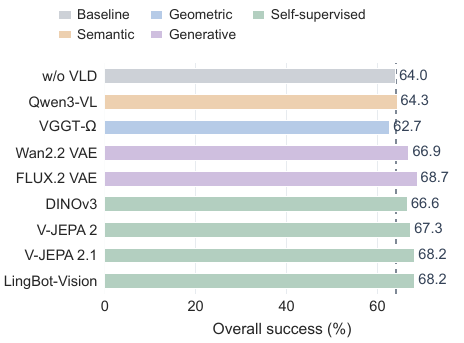}
\caption{\textbf{Effect of visual teacher choice.} Overall success (\%) on RoboCasa-GR1 with 100 demonstrations per task. Colors indicate pretraining families. The gray bar and dashed line denote the wrist-EEF baseline (64.0\%), which uses neither teacher features nor dynamics supervision. Each teacher supplies both current visual inputs and dynamics targets.}
\label{fig:teachers}
\end{figure}

\paragraph{Visual teacher choice.}
\cref{fig:teachers} compares visual teachers spanning semantic, geometric, generative, and self-supervised pretraining.
We evaluate the SigLIP encoder of Qwen3-VL-2B~\citep{bai2025qwen3vl}, VGGT-$\Omega$-1B~\citep{wang2026vggt}, the VAEs of Wan2.2-TI2V-5B~\citep{wan2025wan} and FLUX.2-Klein-Base-4B~\citep{bfl2025flux2}, and ViT-L variants of DINOv3~\citep{simeoni2026dinov3}, V-JEPA 2~\citep{assran2025vjepa2}, V-JEPA 2.1~\citep{mur2026vjepa21}, and LingBot-Vision~\citep{fu2026vision}.
Our default teacher, LingBot-Vision (68.2\%), ranks among the strongest teachers alongside FLUX.2 VAE (68.7\%) and V-JEPA 2.1 (68.2\%).
Surprisingly, self-supervised teachers achieve comparably strong performance to VAE teachers from text-conditioned generative models, despite being pretrained on images or videos through discriminative objectives without explicit vision-language alignment.
Both families outperform the semantic and geometric teachers, which achieve 64.3\% and 62.7\%, respectively.
The competitive performance of self-supervised teachers highlights their potential as a visual foundation for world-action modeling, motivating broader exploration beyond generative representations.

\begin{table}[!t]
\centering
\captionsetup{skip=4pt}
\caption{\textbf{Contribution of pretrained DiT.} RoboCasa-GR1 success rates (\%) with 100 demonstrations per task. All variants use FLUX.2 VAE latents. Scratch/pretrained indicates DiT initialization. Feedforward (FF) predicts latent differences; Denoising (DN) predicts future latents, following their preferred targets in \cref{tab:prediction-objective}.}
\label{tab:flux-dit-study}
\small
\setlength{\tabcolsep}{3pt}
\begin{tabular*}{\columnwidth}{@{\extracolsep{\fill}}lrrr@{}}
\toprule
Configuration & Art. (6) & PnP (18) & Overall (24) \\
\midrule
\model{}, FF, scratch & \textbf{66.0} & \textbf{69.6} & \textbf{68.7} \\
\midrule
FLUX.2, FF, scratch & 59.7 & 55.2 & 56.3 \\
FLUX.2, FF, pretrained & 65.0 & 66.3 & 66.0 \\
FLUX.2, DN, pretrained & 58.0 & 55.3 & 56.0 \\
\bottomrule
\end{tabular*}
\end{table}

\paragraph{Contribution of pretrained DiT.}
The strong VAE-only results motivate examining what the accompanying pretrained DiT can further contribute.
Using the FLUX.2-4B DiT, we compare three settings: (1) feedforward prediction with random initialization, (2) feedforward prediction with pretrained weights, and (3) pretrained denoising of future latents, which preserves its native denoising formulation.
As shown in \cref{tab:flux-dit-study}, pretrained denoising achieves only 56.0\%, comparable to feedforward training from scratch (56.3\%), suggesting that retaining the generative formulation can offset the benefit of pretrained weights.
With the same pretrained initialization, feedforward prediction reaches 66.0\%, a 10-point gain over denoising.
This shows that weights learned through denoising can support feedforward prediction in the same visual latent space, despite the change in objective.
Pretraining improves feedforward performance by 9.7 points over random initialization, confirming its value when paired with a suitable modeling objective.
Yet \model{} with DiT-B and the same VAE achieves 68.7\%, outperforming the pretrained 4B DiT (66.0\%) despite our much smaller policy backbone.
Together, these results favor feedforward dynamics modeling over generative denoising, and suggest the efficacy of pretraining which depends on proper modeling objectives.

\begin{figure}[!t]
\centering
\captionsetup{skip=4pt}
\includegraphics[width=\linewidth]{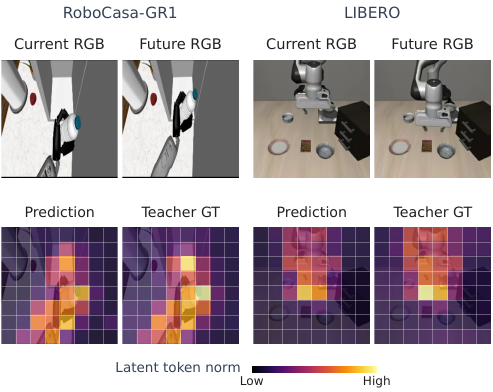}
\caption{\textbf{Visualization of visual latent dynamics.}}
\label{fig:latent-predictions}
\end{figure}

\paragraph{Visualization of visual latent dynamics.}
\cref{fig:latent-predictions} visualizes predicted and teacher latent differences on RoboCasa-GR1 and LIBERO examples.
The ground-truth latent differences emphasize the moving hand or gripper and nearby interaction regions, with weaker responses over the static background.
The predictions broadly reproduce such distributions, despite slight differences in magnitudes and locations.
This suggests that VLD effectively captures motion information.

\begin{table}[!t]
\centering
\captionsetup{skip=4pt}
\caption{\textbf{Inference cost under matched inputs.} V/A denotes visual/action iterations. Memory denotes peak GPU allocation.}
\label{tab:inference-cost}
\scriptsize
\setlength{\tabcolsep}{1pt}
\begin{tabular*}{\columnwidth}{@{\extracolsep{\fill}}lrrrrr@{}}
\toprule
Method & V/A & Params (B) & Mem. (GiB) & Latency (ms) & TFLOPs \\
\midrule
LingBot-VA~\citep{li2026lingbotva} & 3/10 & 5.79 & 12.00 & 769.5 & 18.82 \\
Fast-WAM~\citep{yuan2026fastwam} & 0/10 & 6.73 & 12.66 & 234.0 & 1.46 \\
ImageWAM~\citep{zhang2026imagewam} & 0/4 & 4.60 & 9.04 & 66.8 & 2.29 \\
NowWAM~\citep{wang2026nowwam} & 0/4 & 4.55 & 8.94 & 61.8 & 2.29 \\
VLA-JEPA~\citep{sun2026vlajepa} & 0/4 & 2.28 & 4.30 & 42.5 & 0.55 \\
DIAL~\citep{chen2026dial} & 0/4 & 3.65 & 6.90 & 55.6 & 1.06 \\
\midrule
\model{} (\acs*{dit}-B) & 0/4 & 2.61 & 4.92 & 54.8 & 0.73 \\
\model{} (\acs*{dit}-L) & 0/4 & 3.11 & 5.82 & 57.6 & 0.80 \\
\bottomrule
\end{tabular*}
\end{table}

\paragraph{Inference efficiency.}
\cref{tab:inference-cost} shows that under matched RoboCasa-GR1 inputs, \model{} is more efficient than WAMs across parameters, memory, latency, and FLOPs, while showing competitive performance (\cref{tab:robocasa-gr1,tab:simpler,tab:libero-combined}).
Among latent predictive models, our efficiency falls between VLA-JEPA and DIAL, remaining close to both while achieving significantly stronger performance (\cref{tab:robocasa-gr1,tab:simpler,tab:libero-combined}).

\subsection{Discussion}
Our results support feedforward latent-difference prediction as a promising alternative to visual generative modeling in WAMs, featuring higher efficiency and better dynamics-action synergy.
The effectiveness in domain-specific training motivates large-scale video pretraining (\eg, human data), where the greater potential of VLD remains to be established given challenges like embodiment gap, camera motion, and potential limitations imposed by the visual teacher.

\section{Conclusion}
\label{sec:5_conclusion}

We present \model{}, proposing feedforward modeling of \acf{vld} as a promising approach for WAMs.
The visual stream learns latent changes across physical time rather than flow velocities along noise time, effectively supporting action prediction without visual denoising or future-latent sampling.
Experiments across four robot benchmarks demonstrate strong manipulation performance.
Analyses demonstrate the effectiveness of \ac{vld} learning, the advantages of latent-difference target and feedforward modeling, and the competitiveness of non-generative visual teachers.
Our findings support \ac{vld} as a practical alternative to visual generative modeling for robot action learning.

\section*{Acknowledgments}
This work was supported by Ant Group Research Intern Program.
We also acknowledge the assistance of OpenAI Codex in refining author-written text and formatting the manuscript in LaTeX.
All tool-generated code and figures were reviewed, edited, or approved by the authors, who take full responsibility for the final manuscript.
No generative AI tools were used for data creation or annotation.

{
    \small
    \bibliographystyle{ieeenat_fullname}
    \bibliography{reference}
}

\clearpage
\providecommand{\mainpapercref}[2]{\cref{#1}}
\appendix
\setcounter{page}{1}
\renewcommand{\thepage}{S\arabic{page}}
\setcounter{figure}{0}
\setcounter{table}{0}
\setcounter{equation}{0}
\renewcommand{\thefigure}{S\arabic{figure}}
\renewcommand{\thetable}{S\arabic{table}}
\renewcommand{\theequation}{S\arabic{equation}}
\renewcommand{\theHfigure}{supp.\arabic{figure}}
\renewcommand{\theHtable}{supp.\arabic{table}}
\renewcommand{\theHequation}{supp.\arabic{equation}}

\suppressfloats[t]

\section{Implementation Details}
\label{sec:supp-implementation}

\subsection{Policy Architecture}
We provide implementation details for the DiT policy illustrated in \mainpapercref{fig:model}{the model figure}.
Current teacher features are mapped to the DiT input space by a linear projection.
When available, proprioceptive state is embedded by a two-layer MLP.
Noisy actions are linearly embedded, concatenated with sinusoidal flow-time embeddings along the feature dimension, and processed by a two-layer MLP to produce action tokens per chunk.

The VLM (Qwen3-VL-2B~\citep{bai2025qwen3vl}) receives the same current observation images as the visual teacher, together with the prompt ``Your task is \{instruction\}. Given your observation, infer the latent visual dynamics.''
Both the VLM and visual teacher use $256\times256$ input images, with encoder-specific normalization.
Within a single VLM forward pass, we extract the output hidden states of query tokens, whose number matches the teacher grid tokens ($K=64$) per view.
The VLM output tokens are projected to conditioning width to supply cross-attention keys and values to both DiT streams.

\Cref{tab:supp-architecture} provides details of two DiT policies, which mainly follow GR00T DiT configurations~\citep{bjorck2025gr00t}.
A linear dynamics head maps the final visual features to the teacher feature dimension.
A two-layer MLP maps the final action features to flow velocities for one action chunk.

\subsection{Visual Dynamics Learning}
For RoboCasa-GR1, Simpler-Env, and LIBERO, each training clip contains nine consecutive observations starting at $t$.
The frozen LingBot teacher independently encodes the first and last frames; their spatial patch features are adaptively average-pooled to an $8\times8$ grid.
The supervision target is the difference between the pooled future and current features, corresponding to an interval of $\delta=8$ steps.
The teacher remains in evaluation mode, and its features are detached from the optimization graph.
At episode boundaries, future indices are clamped to the final available frame, and the resulting targets remain included in dynamics supervision.

\Cref{tab:supp-dynamics} lists the settings for the hybrid dynamics objective defined in the main paper.
RoboCasa-GR1 and Simpler-Env use a single input view.
For LIBERO, we downweight wrist-view dynamics supervision to mitigate sensitivity to view-specific noise, such as motion blur, using a weight of $0.1$ relative to the primary view.

\begin{table}[t!]
\centering
\captionsetup{skip=4pt}
\caption{\textbf{Policy architecture.}}
\label{tab:supp-architecture}
\small
\setlength{\tabcolsep}{4pt}
\begin{tabular*}{\columnwidth}{@{\extracolsep{\fill}}lcc@{}}
\toprule
Setting & DiT-B & DiT-L \\
\midrule
Internal width & 768 & 1536 \\
Attention heads & 12 & 32 \\
Head dimension & 64 & 48 \\
Transformer blocks & 16 & 16 \\
Conditioning width & 1024 & 1024 \\
Output projection width & 1024 & 1024 \\
Visual grid per view & $8\times8$ & $8\times8$ \\
VLM query tokens per view & 64 & 64 \\
Action chunk length & 8 & 8 \\
\bottomrule
\end{tabular*}
\end{table}

\begin{table}[t!]
\centering
\captionsetup{skip=4pt}
\caption{\textbf{Visual dynamics learning settings.} View weights are normalized by their sum when combining per-view losses.}
\label{tab:supp-dynamics}
\small
\setlength{\tabcolsep}{3pt}
\begin{tabular*}{\columnwidth}{@{\extracolsep{\fill}}ll@{}}
\toprule
Setting & Value \\
\midrule
Smooth-L1 transition parameter & 1 \\
Cosine coefficient $\lambda_{\cos}$ & 1 \\
Dynamics loss weight $\lambda_{\mathrm{dyn}}$ & 0.5 \\
Single-view loss weight & 1 \\
LIBERO primary / wrist weights & 1 / 0.1 \\
\bottomrule
\end{tabular*}
\end{table}

\subsection{Action Sampling}
For action flow matching, we draw $b\sim\mathrm{Beta}(1.5,1)$ and set $\tau=0.999(1-b)$.
The timestep embedding uses 1000 discrete buckets.
The standard GR00T-based recipe repeats each conditioning example four times with independently sampled action noise and flow time.
The action loss excludes padded timesteps and dimensions, averages valid entries within each sample, and then averages samples.

During inference, the policy iteratively computes the action flow velocity and integrates with four Euler steps to derive the final predicted action chunk. After denormalization, the policy executes the prediction before processing the next observation.
Execution stops early if the evaluation environment reaches its stopping condition.

\section{Training and Evaluation Protocols}
\label{sec:supp-protocols}

\subsection{Data Processing}
\paragraph{RoboCasa-GR1.}
We use 100 or 1000 demonstrations per task across 24 tasks, yielding 2400 or 24000 demonstrations, respectively.
The 24 tasks are sampled with equal probability, and the 100-demo setting selects the first 100 episodes of each task.
The policy uses one camera view and proprioceptive state.
Wrist augmentation appends the poses of both wrists to the 29D joint actions.
Each wrist contributes a 3D position and a 6D rotation representation, giving 47D robot actions in total.
For state encoding, the 29D joint states are encoded as 58D sine and cosine features; the wrist position coordinates are encoded by ``mean/std'' normalization and clipped to $[-5,5]$, while the wrist rotation components receive no additional normalization.
These 18D wrist state features are concatenated with the 58D joint state features to form the 76D state features as policy input.
For action encoding, all 47D actions use ``mean/std'' normalization with clipping to $[-5,5]$. All 47D actions are supervised while only the 29D joint actions are executed during evaluation.

\paragraph{Simpler-Env.}
We train on 87212 Fractal episodes and 53192 Bridge episodes, sampling the two datasets with equal probability.
Fractal and Bridge datasets use separate normalization statistics.
To use a consistent observation interface across Fractal and Bridge, the policy receives a single camera view without proprioceptive state.
Actions comprise 6D end-effector motion increments and a binary gripper command.
Continuous components use percentile-based normalization with the 1st and 99th percentiles (q01/q99) as bounds, while the gripper retains its binary representation.

\paragraph{LIBERO.}
We jointly train on the Spatial, Object, Goal, and Long suites, each containing ten tasks.
The preprocessed training sets contain 432, 454, 428, and 379 episodes, respectively, for a total of 1693 demonstrations.
The four suites are sampled with equal probability.
The policy receives the primary and wrist views and an 8D proprioceptive state comprising a 3D end-effector position, a 3D axis-angle orientation, and two gripper joint positions.
All eight state dimensions use ``min/max'' normalization.
Actions comprise 6D end-effector motion increments and a binary gripper command.
The six continuous action components use ``min/max'' normalization, while the gripper command is left unchanged.

\subsection{Training}
\Cref{tab:supp-optimization} summarizes the shared optimization settings.
We fine-tune the VLM end to end, including its visual encoder and merger, while keeping the visual teacher frozen.

\begin{table}[t!]
\centering
\captionsetup{skip=4pt}
\caption{\textbf{Shared optimization settings.}}
\label{tab:supp-optimization}
\small
\begin{tabular}{ll}
\toprule
Setting & Value \\
\midrule
Optimizer & AdamW \\
$(\beta_1,\beta_2)$; $\epsilon$ & $(0.9,0.95)$; $10^{-8}$ \\
Weight decay & $10^{-2}$ \\
Learning rate (DiT / VLM) & $10^{-4}$ / $10^{-5}$ \\
Learning-rate schedule & Cosine \\
Global batch size & $32 \times 8 = 256$ \\
Gradient clipping & 1.0 \\
DiT dropout & 0.2 \\
Loss weight (action / dynamics) & 1.0 / 0.5 \\
Horizon / execution length & 8 / 8 \\
Action denoising steps & 4 \\
\bottomrule
\end{tabular}
\end{table}

Both the VLM and visual teacher receive $256\times256$ images with encoder-specific normalization.
Simpler-Env, LIBERO, and the 100-demo RoboCasa-GR1 setting use 40k updates with 2k warmup updates; the 1000-demo RoboCasa-GR1 setting uses 160k updates with 8k warmup updates.
RoboCasa-GR1 applies the benchmark-specific crop before resizing, while Simpler-Env resizes the full RGB frame.
Both use color jitter with brightness, contrast, saturation, and hue magnitudes of $(0.3,0.4,0.5,0.08)$, followed by a random crop with scale $[0.95,1]$.
For LIBERO, we follow prior works~\citep{zhang2026imagewam,wang2026nowwam} to apply augmentation with probability 0.65.
The primary view uses color-jitter magnitudes of $(0.3,0.3,0.25,0.04)$, gamma in $[0.8,1.25]$, exposure in $[-0.25,0.25]$ EV, and Gaussian noise with standard deviation 0.015 for RGB values in $[0,1]$.
Spatial augmentation uses a crop scale of $[0.92,1]$ and rotations within $\pm8^\circ$.
The wrist view shares the primary view's color, gamma, and exposure transforms, without its spatial or noise augmentation.
Augmentation parameters are shared across frames within each view to preserve temporal consistency.

\subsection{Evaluation}
RoboCasa-GR1 comprises 6 articulated-object tasks and 18 pick-and-place tasks.
The overall success rate is averaged uniformly over all 24 tasks.
Following the official metric~\citep{bjorck2025gr00t}, we report any-step success: an episode is successful if the environment's success criterion is met at any point during the rollout, including within an executed action chunk.

For Simpler-Env, we use the visual-matching setting and report final-step success following prior work~\citep{sun2026vlajepa}: success is determined by whether the task criterion is satisfied at the end of the rollout under the prescribed simulation-step budget.
Results are reported separately for the Google and WidowX robots, with each embodiment's average computed over its four task columns in \mainpapercref{tab:simpler}{the Simpler-Env results table}.
For this aggregation, the Google Drawer score combines rollouts from its six drawer environments into a single task-column score.
Evaluation on the Google robot retains the benchmark's sticky-gripper behavior.

For LIBERO, we evaluate 50 rollouts per task across ten tasks in each of the four suites, and report the mean suite-level success rate.
For LIBERO-Plus, we evaluate every case in the seven perturbation categories with one rollout per case.
The overall success rate is computed over all cases, while each category's success rate is computed over the cases in that category.
\Cref{tab:libero-full} reports the complete suite-level and perturbation-category results.

Baseline results are taken from the sources cited in the corresponding table rows.

\begin{table*}[t!]
\centering
\caption{\textbf{Full breakdown of LIBERO and LIBERO-Plus results (\%).}
Success rates are reported for each LIBERO task suite and LIBERO-Plus perturbation category.
Citations indicate reporting sources.}
\label{tab:libero-full}
\footnotesize
\setlength{\tabcolsep}{3pt}
\begin{tabular*}{\textwidth}{@{\extracolsep{\fill}}lrrrrr@{\hspace{9pt}}rrrrrrrr@{}}
\toprule
\multirow{2}{*}[-2pt]{Method} & \multicolumn{5}{c}{LIBERO} & \multicolumn{8}{c}{LIBERO-Plus} \\
\cmidrule(lr){2-6}\cmidrule(l){7-14}
& Spa. & Obj. & Goal & Long & \textbf{Avg.} & Cam. & Robot & Lang. & Light & Bkg. & Noise & Layout & \textbf{Overall} \\
\midrule
$\pi_0$~\citep{sun2026vlajepa} & 96.8 & 98.8 & 95.8 & 85.2 & 94.2 & 13.8 & 6.0 & 58.8 & 85.0 & 81.4 & 79.0 & 68.9 & 53.6  \\
OpenVLA-OFT~\citep{sun2026vlajepa} & 97.6 & 98.4 & 97.9 & 94.5 & 97.1 & 56.4 & 31.9 & 79.5 & 88.7 & 93.3 & 75.8 & 74.2 & 69.6  \\
VLA-JEPA~\citep{sun2026vlajepa} & 96.2 & 99.6 & 97.2 & 95.8 & 97.2 & 63.3 & 67.1 & 85.4 & 95.6 & 93.6 & 66.3 & 85.1 & 79.5  \\
Fast-WAM~\citep{zhang2026imagewam} & 98.2 & 100.0 & 97.0 & 95.2 & 97.6 & 16.4 & 44.5 & 68.9 & 78.2 & 53.7 & 37.7 & 60.7 & 51.5 \\
ImageWAM~\citep{zhang2026imagewam} & 97.2 & 99.2 & 98.8 & 98.4 & 98.4 & 80.8 & 50.3 & 91.4 & 98.1 & 85.5 & 93.8 & 80.5 & 83.1  \\
$\pi_{0.5}$~\citep{wang2026nowwam} & 98.8 & 98.2 & 98.0 & 92.4 & 96.9 & 78.4 & 73.6 & 80.8 & 96.2 & 94.1 & 89.0 & 84.5 & 84.4  \\
NowWAM~\citep{wang2026nowwam} & 99.5 & 100.0 & 97.5 & 96.5 & 98.4 & 88.6 & 70.5 & 87.5 & 98.3 & 93.0 & 97.4 & 82.4 & 87.7 \\
\midrule
\model{} (\acs*{dit}-B) & 98.8 & 99.6 & 98.8 & 96.2 & 98.4 & 72.9 & 56.3 & 86.2 & 97.0 & 97.0 & 92.8 & 80.7 & 82.1  \\
\model{} (\acs*{dit}-L) & 98.0 & 100.0 & 99.2 & 96.4 & 98.4 & 85.5 & 60.6 & 89.1 & 97.2 & 98.0 & 93.8 & 82.0 & 85.7  \\
\bottomrule
\end{tabular*}
\end{table*}

\section{Detailed Settings of Analyses}
\label{sec:supp-comparisons}

\subsection{Objective Implementation}
The supervision and target variants are defined in \mainpapercref{tab:supervision-targets,tab:prediction-objective}{the dynamics-supervision and prediction-target tables}.
For denoising, visual and action streams receive independent Gaussian noise at a shared flow time.
The visual stream is trained by flow matching, using mean squared error (MSE) between predicted and target velocities in the teacher feature space.
For feedforward current, future, and difference prediction, the policy inputs remain fixed; only the visual supervision target changes.

\subsection{Visual Teacher Adaptation}
In the compact-policy teacher comparison, all teachers are frozen and their spatial features are pooled to an $8\times8$ grid.
Teacher-specific projections accommodate different channel dimensions.
Image-based visual teachers encode the current and future images independently, including LingBot-Vision~\citep{fu2026vision}, DINOv3~\citep{simeoni2026dinov3}, the Qwen3-VL visual encoder~\citep{bai2025qwen3vl}, and FLUX.2 VAE~\citep{bfl2025flux2}.
For V-JEPA 2~\citep{assran2025vjepa2} and 2.1~\citep{mur2026vjepa21}, the current input is encoded as a static tubelet containing only the current image.
The future target uses the final temporal features of the observed training clip, and the difference is taken relative to the separately encoded current features.
This preserves the video teacher's temporal representation without exposing future frames to the policy input.
Wan~\citep{wan2025wan} uses its causal video VAE: the first latent represents the current image, and the target is the difference between the last and first temporal latents.
VGGT~\citep{wang2026vggt} jointly encodes the endpoint pair to construct the target, but the policy's current features are obtained from a separate current-only encoding.
Across these teachers, the target represents change in the teacher's own feature space.
Teacher choice changes both the current visual input and the supervision target, so this study evaluates their combined effect.

\subsection{Pretrained FLUX.2 DiT}
The FLUX.2 variants in \mainpapercref{tab:flux-dit-study}{the pretrained-DiT comparison table} use the native 4B visual DiT with an action expert.
At an input resolution of $256\times256$, VAE features retain their native $16\times16$ grid.
A frozen Qwen3-4B text encoder provides language conditioning.
These architectural and input settings are shared across all three FLUX.2 variants, with a visual-loss weight of 0.5 for both feedforward (FF) and denoising (DN) objectives.

The three variants assess DiT pretraining and visual prediction formulation through two comparisons.
First, scratch FF and pretrained FF use the same latent-difference prediction objective and differ only in visual DiT initialization, assessing the contribution of pretraining.
Second, pretrained FF and pretrained DN start from the same pretrained visual DiT weights and compare feedforward latent-difference prediction with future-latent denoising.
The compact \model{} policy also uses FLUX.2 VAE in this experiment, with an $8\times8$ grid, Qwen3-VL conditioning, and a much smaller DiT.
Therefore, its comparison with the FLUX.2 variants evaluates the complete policy configurations.

\section{Additional Results}
\label{sec:supp-results}
\subsection{LIBERO and LIBERO-Plus}
\label{sec:libero-full}
\Cref{tab:libero-full} gives the suite-level and perturbation-level results corresponding to \mainpapercref{tab:libero-combined}{the LIBERO and LIBERO-Plus overall-results table}.
Robot perturbations remain the most difficult category for both \model{} sizes, with success rates of 56.3\% and 60.6\%.

\subsection{RoboTwin 2.0}
\label{sec:supp-robotwin}
We provide additional results of training and evaluating \model{} on RoboTwin 2.0~\citep{chen2026robotwin}, which evaluates bimanual manipulation across 50 tasks.
We train on clean demonstrations only and evaluate the same policy in both clean and randomized environments, denoted clean-to-clean (C2C) and clean-to-randomized (C2R), respectively.

\paragraph{Data processing.}
We use 50 clean demonstrations per task, totaling 2500 demonstrations, without additional embodied pretraining.
The VLM, visual teacher, and DiT policy remain the same as in the main experiments.
Following the multi-view composition used in prior works~\citep{yuan2026fastwam,zhang2026imagewam}, we concatenate the head and two wrist views into a single image for both VLM and visual teacher.
The head image is resized to $256\times320$ and placed above the two wrist images, each resized to $128\times160$ and arranged side by side in left-to-right order.
This produces a $384\times320$ composite (height $\times$ width), using the same layout during training and evaluation.
The visual teacher's patch features are pooled to a $12\times10$ grid, yielding 120 visual tokens per composite; the VLM uses 120 corresponding query tokens.
The policy receives a 14D proprioceptive state and predicts 14D actions, with both vectors ordered as left-arm joints (6), left gripper (1), right-arm joints (6), and right gripper (1).
All state and action dimensions, including the continuous gripper values, use ``mean/std'' normalization with statistics on the clean training set.
During evaluation, the predicted actions are denormalized and executed as absolute arm-joint and gripper targets by the native joint-space controller.

\paragraph{Training.}
We train for 40k updates with 2k warmup updates and a global batch size of 256, using the optimizer and loss weights in \cref{tab:supp-optimization}.
Each data clip contains nine observations sampled at offsets $0,2,\ldots,16$, so the visual-dynamics target spans 16 action steps.
The policy predicts 16 actions per observation and executes the full chunk, using four Euler steps for action sampling.
Augmentation is applied to the composite image with parameters shared across the clip.
Color-jitter magnitudes for brightness, contrast, saturation, and hue are $(0.3,0.4,0.5,0.08)$; gamma and exposure are sampled from $[0.8,1.25]$ and $[-0.25,0.25]$ EV, respectively.
Gaussian noise has standard deviation 0.015 for RGB values in $[0,1]$, and the random crop scale is $[0.95,1]$.

\paragraph{Evaluation.}
We evaluate 100 episodes per task for both C2C and C2R conditions, using unseen instruction templates and task-specific step limits.
Initial scenes are screened for expert feasibility, and accepted scenes and instructions are cached for reuse across checkpoints.
The trained policy is fixed across the clean and randomized conditions.
C2C and C2R report mean success rates over the 50 tasks; Average is the arithmetic mean of C2C and C2R.

\begin{table}[t!]
\centering
\captionsetup{skip=4pt}
\caption{\textbf{RoboTwin 2.0 without additional embodied pretraining (\%).} All methods use clean demonstrations for task training. Citations identify reporting sources. The OpenWAM entry denotes the OpenWAM-Study without additional embodied pretraining. ImageWAM C2R is inferred from its release announcement. \resultranklegend{}}
\label{tab:supp-robotwin}
\small
\setlength{\tabcolsep}{3pt}
\begin{tabular*}{\columnwidth}{@{\extracolsep{\fill}}lrrr@{}}
\toprule
Method & C2C & C2R & \textbf{Average} \\
\midrule
StarVLA~\citep{wang2026openwam} & 46.5 & 3.2 & 24.9 \\
AHA-WAM~\citep{wang2026openwam} & 64.3 & 3.2 & 33.8 \\
Fast-WAM~\citep{wang2026openwam} & 77.8 & 1.9 & 39.9 \\
OpenWAM~\citep{wang2026openwam} & \resultbest{87.0} & 14.5 & 50.8 \\
ImageWAM~\citep{zhang2026imagewam} & -- & 18.1 & -- \\
\midrule
\model{} (\acs*{dit}-B) & 81.2 & \resultsecond{23.9} & \resultsecond{52.5} \\
\model{} (\acs*{dit}-L) & \resultsecond{83.3} & \resultbest{27.9} & \resultbest{55.6} \\
\bottomrule
\end{tabular*}
\end{table}

\paragraph{Results.}
\Cref{tab:supp-robotwin} compares methods trained on clean demonstrations without additional embodied pretraining.
Our DiT-L achieves the highest C2R success rate and average, exceeding OpenWAM by 13.4 and 4.8 percentage points, respectively.
Scaling from DiT-B to DiT-L improves both C2C and C2R, raising the average from 52.5\% to 55.6\%.

\begin{figure}[!t]
\centering
\captionsetup{skip=4pt}
\includegraphics[width=\linewidth]{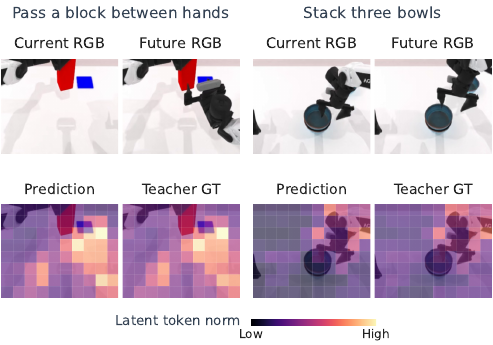}
\caption{\textbf{Additional VLD visualizations on RoboTwin 2.0.} We display the head-camera region for two different tasks: block handover (left) and bowl stacking (right).}
\label{fig:supp-latent-robotwin}
\end{figure}

\begin{figure}[!t]
\centering
\captionsetup{skip=4pt}
\includegraphics[width=\linewidth]{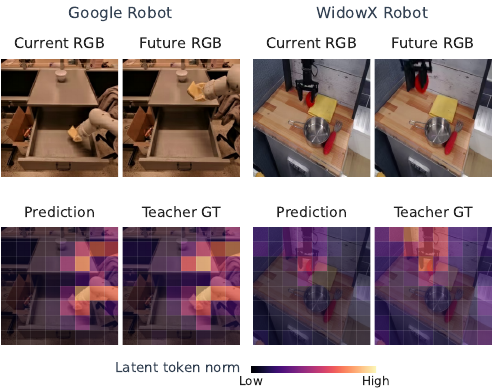}
\caption{\textbf{Additional VLD visualizations on Simpler-Env domains.} The domains cover two embodiments: Fractal Google Robot (left) and Bridge WidowX Robot (right).}
\label{fig:supp-latent-simpler}
\end{figure}

\section{Inference Efficiency}
\label{sec:inference-efficiency-supp}
For \mainpapercref{tab:inference-cost}{the inference-cost table}, we use an RTX 5880 Ada GPU and perform action prediction with one sample.
All methods share the same inputs, including one $224\times224$ RGB view, a language instruction, and a 76D state. The outputs are 47D actions with a chunk length of 8.
Memory denotes peak GPU allocation, and latency is reported per action chunk.
Parameter counts cover resident inference modules.
FLOPs are measured in a separate untimed pass over matrix multiplications, convolutions, and attention, counting a multiply-add as two operations.
The V/A column indicates visual and action sampling iterations.
Zero visual iteration excludes visual denoising, but still requires a forward pathway for prefilling.

\section{Visualization Details}
\label{sec:supp-visualization}
The visualizations in \mainpapercref{fig:latent-predictions}{the qualitative-example figure} compare latent differences from model prediction and teacher ground truth.
After pooling, we compute the channel-wise $\ell_2$ norm of each latent difference at every grid location.
In these examples, regions with larger norms coincide with robot motion and interaction, while static backgrounds and textures show weaker responses.
This spatial correspondence suggests the potential of visual latent dynamics to capture action-relevant changes in video.

\Cref{fig:supp-latent-robotwin,fig:supp-latent-simpler} provide additional examples on RoboTwin 2.0 and Simpler-Env domains using the corresponding DiT-L checkpoints.
All prediction and teacher maps in these two figures share a common color scale.

\section{Limitations and Future Work}
\label{sec:supp-limitations}
Our method exhibits strong generalization, as demonstrated by the performance on LIBERO-Plus and RoboTwin C2R (\cref{tab:libero-full,tab:supp-robotwin}), yet perturbations in camera pose and robot initial state remain challenging.
These difficulties suggest that pronounced camera motion or unusual viewpoints may reduce the effectiveness of VLD for robot action learning.
Such sensitivity may stem in part from limitations of the visual teacher, which motivates exploring large-scale self-supervised video pretraining for more robust dynamics representations as a future direction.

\end{document}